\documentclass[10pt,letterpaper,twocolumn]{article}
\usepackage[T1]{fontenc}
\usepackage{newtxtext}
\usepackage[margin=0.75in]{geometry}
\usepackage[hyphens]{url}
\usepackage{graphicx}
\usepackage{natbib}
\usepackage{caption}
\usepackage{microtype}
\usepackage{algorithm}
\usepackage{algorithmic}
\usepackage{booktabs}
\usepackage{amsmath}
\usepackage{amssymb}
\usepackage{multirow}
\usepackage{float}
\usepackage{placeins}
\newtheorem{theorem}{Theorem}

\title{GOCS: Gradient Backpropagation of One Chunk is All You Need for Streaming Video Generation}
\makeatletter
\ifdefined\lx@add@email
  \author{%
    Xingyu Zhang\lx@add@affiliation{Ant Group}\lx@add@email{zxy449919@antgroup.com}
    \and
    Yingjie Yin\lx@add@affiliation{Ant Group}\lx@add@email{gaoshi.yyj@antgroup.com}%
    \lx@add@contact[role=contribution]{Corresponding author and team leader}
    \and
    Shihao Wang\lx@add@affiliation{Ant Group}\lx@add@email{shihao.wsh@antgroup.com}%
    \lx@add@contact[role=contribution]{Team leader}
    \and
    Chenguang Ma\lx@add@affiliation{Ant Group}\lx@add@email{chenguang.mcg@antgroup.com}%
    \lx@add@contact[role=contribution]{Team leader}%
  }
\else
\author{
Xingyu Zhang \quad Yingjie Yin\textsuperscript{*$\dagger$} \quad Shihao Wang\textsuperscript{$\dagger$} \quad Chenguang Ma\textsuperscript{$\dagger$}\\[1mm]
{\normalsize Ant Group}\\
{\small\ttfamily \{zxy449919, gaoshi.yyj, shihao.wsh, chenguang.mcg\}}\\
{\small\ttfamily @antgroup.com}\\[3.2mm]
{\footnotesize \textsuperscript{*}Corresponding author.\quad
\textsuperscript{$\dagger$}Team leader.}
\vspace{-5.5mm}
}
\fi
\makeatother
\date{}

\begin{document}
\raggedbottom

\maketitle

\begin{abstract}
Autoregressive streaming video generation enables low-latency, long-horizon synthesis, but scaling on-policy training to foundation models is constrained by activation memory. Conventional multi-chunk backward retains a separate computation graph for every supervised chunk, so peak memory grows with the rollout length. We introduce GOCS (Gradient backpropagation of One Chunk for Streaming), a memory-efficient framework that separates full-window trajectory construction from gradient computation. GOCS first records a no-grad rollout, constructs a single full-window distribution-matching target, and then replays the trajectory in temporal order while immediately backpropagating each supervised chunk. Under stop-gradient inter-chunk transitions, exact cache replay, and fixed parameters during gradient accumulation, we prove that sequential chunk backward yields the same generator gradient as simultaneous full-window backward. This reduces peak generator memory from $O(|\mathcal G|M+C)$ to $O(M+C)$ while leaving the training target unchanged. The resulting memory profile enables 480p on-policy training of Wan2.1-T2V-14B with less than 60GB of memory per GPU. To our knowledge, GOCS provides the first demonstration of 480p on-policy streaming refinement for a 14B video foundation model within this memory envelope, turning a previously memory-prohibitive procedure into a practical training recipe without modifying the inference stack. Experiments show that GOCS achieves state-of-the-art streaming performance at both 1.3B and 14B scales under four-step, multi-resolution generation. These results establish that full-window distribution matching does not require simultaneous retention of all supervised-chunk computation graphs.
\end{abstract}

\section{Introduction}

Interactive world models~\cite{huang2026vid2worldcraftingvideodiffusion,robbyantteam2026advancingopensourceworldmodels}, game simulation~\cite{tang2026hunyuangamecraft2,yu2025gamefactorycreatingnewgames}, embodied intelligence~\cite{wang2026interactiveworldsimulatorrobot}, and interactive content creation~\cite{ye2025yanfoundationalinteractivevideo} require video generators that respond with low latency while remaining coherent beyond a fixed clip. Bidirectional video diffusion models deliver strong visual quality, but their fixed-window generation and global spatiotemporal attention are ill-suited to incremental interaction. Autoregressive streaming generators instead emit video chunk by chunk, offering a natural path toward responsive, long-horizon synthesis.

Recent methods convert pretrained bidirectional models into causal, few-step generators through architectural adaptation, distillation, and on-policy refinement~\cite{huang2025selfforcing,yin2025causvid,liu2025rollingforcing,zhu2026causalforcing}. Self-Forcing~\cite{huang2025selfforcing}, in particular, narrows the train--inference gap by optimizing the generator on its own autoregressive rollouts. Yet scaling such on-policy refinement exposes a fundamental systems bottleneck: the memory cost of multi-chunk backward.

\paragraph{Scaling bottleneck.}
Standard Self-Forcing evaluates a video-level distribution-matching objective over several supervised chunks and backpropagates them jointly. Although inter-chunk transitions are detached, standard backward retains one exit-step computation graph per supervised chunk until the full-window loss is formed. Peak activation memory therefore scales with the number of supervised chunks, making 14B training at 480p impractical even with checkpointing and parameter sharding. Most streaming systems consequently remain at the 1.3B scale; available 14B systems either lower resolution, as in Helios~\cite{yuan2026helios}, or exhibit discontinuities in challenging high-motion scenes, as observed for AnyFlow~\cite{gu2026anyflow}.

\paragraph{Our approach.}
Our key observation is that full-window coupling is required to construct the detached distribution-matching target, but not to maintain differentiable paths across chunks. Once chunk-entry states and inter-chunk transitions are stop-gradient, the generator gradient decomposes into a sum of local per-chunk terms whose computation graphs need not coexist. Based on this observation, we introduce \textbf{GOCS} (\textbf{G}radient backpropagation of \textbf{O}ne \textbf{C}hunk for \textbf{S}treaming). GOCS records a no-grad rollout and the states needed for replay, constructs one detached full-window target, and then replays chunks in temporal order. Each supervised chunk is backpropagated immediately and its graph is released before the next. Under exact cache replay and fixed parameters during gradient accumulation, we prove that this procedure is gradient-equivalent to simultaneous full-window backward. GOCS thus reduces peak generator memory from $O(|\mathcal G|M+C)$ to $O(M+C)$ without changing the target or generator gradient.

Experiments on Wan2.1-T2V~\cite{teamwan2025wan} show that GOCS achieves state-of-the-art streaming performance at both 1.3B and 14B scales under four-step, multi-resolution generation. Its reduced memory footprint enables 480p on-policy refinement of a 14B model with less than 60GB of memory per GPU. Our main contributions are:

\begin{enumerate}
    \item \textbf{Gradient-equivalent decomposition.} We expose the additive per-chunk structure of full-window DMD and prove that sequential chunk backward exactly recovers simultaneous-backward gradients, reducing peak generator memory from $O(|\mathcal G|M+C)$ to $O(M+C)$.
    \item \textbf{One-chunk-backward framework.} GOCS combines no-grad trajectory recording, a single video-level DMD target, and exact temporal-cache replay so that only one supervised-chunk graph is resident, while preserving the training target and forward graph.
    \item \textbf{14B streaming validation.} GOCS enables 480p on-policy refinement of Wan2.1-T2V-14B with less than 60GB of memory per GPU and achieves state-of-the-art four-NFE streaming results at both 1.3B and 14B scales, with multi-resolution inference from one 14B checkpoint.
\end{enumerate}

\section{Related Work}

\subsection{Large-Scale Video Generative Models}

Diffusion Transformers (DiTs)~\cite{peebles2023dit} have become a standard backbone for video generation. Large-scale systems such as CogVideoX~\cite{yang2024cogvideox}, HunyuanVideo~\cite{kong2024hunyuanvideo}, and Sora~\cite{openai2024sora} demonstrate strong visual fidelity and temporal modeling, while flow matching~\cite{lipman2023flow} provides an effective alternative formulation of the generative dynamics. Our backbone, Wan2.1~\cite{teamwan2025wan}, combines a large DiT with flow matching and supports multi-resolution generation at both 1.3B and 14B scales. These models, however, typically process the entire temporal extent with bidirectional attention. Their global temporal modeling is well suited to offline generation but does not directly support causal, chunk-by-chunk decoding. GOCS instead studies how to post-train such a pretrained foundation model for efficient streaming generation without changing its basic generative parameterization.

\subsection{Few-Step Diffusion Distillation}

Low-latency video generation further requires reducing the number of denoising evaluations. Consistency Models~\cite{song2023consistency}, Consistency Trajectory Models~\cite{kim2023ctm}, and Phased Consistency Models~\cite{wang2024phasedconsistencymodels} learn mappings that remain consistent along a probability-flow ODE (PF-ODE) trajectory. Distribution Matching Distillation (DMD)~\cite{yin2024dmd2} instead trains a few-step generator by matching its generated distribution to that of a pretrained diffusion model, and underlies several recent streaming methods. These approaches substantially reduce sampling cost, but acceleration alone does not address the memory required to optimize long generated rollouts. GOCS builds on DMD and focuses on scaling rollout-based optimization without weakening the full-window training signal.

\subsection{Causal and Streaming Video Generation}

Streaming generators produce video incrementally by conditioning each new chunk on previously generated content. Diffusion Forcing~\cite{chen2024diffusionforcing} provides a general framework for assigning different noise levels across a sequence. Building on causal distillation, CausVid~\cite{yin2025causvid} transfers a bidirectional teacher into a causal few-step student, Causal Forcing~\cite{zhu2026causalforcing} improves the initialization and training dynamics of autoregressive distillation, and Rolling Forcing~\cite{liu2025rollingforcing} jointly denoises temporally staggered noise levels to reduce error accumulation. Recent systems such as Helios~\cite{yuan2026helios} and AnyFlow~\cite{gu2026anyflow} further explore streaming generation at the 14B scale.

On-policy methods address exposure bias by training on histories produced by the generator itself. Self-Forcing~\cite{huang2025selfforcing} performs autoregressive rollout training with a video-level distribution-matching objective, and LongLive~\cite{yang2025longlive} and Self-Forcing++~\cite{yin2025selfforcingpp} extend this paradigm toward longer generation. However, retaining differentiable computations for multiple supervised chunks makes such training difficult to scale. Complementary inference-time techniques, including DeepForcing~\cite{xu2025deepforcing}, FLEX~\cite{li2026flex}, and Infinity-RoPE~\cite{Yesiltepe2025infinityrope}, target long-horizon cache or positional degradation without modifying training. In contrast, GOCS targets the backward realization of on-policy training: it decomposes full-window DMD backward into gradient-equivalent single-chunk replays, enabling memory-efficient refinement at both 1.3B and 14B scales while remaining compatible with inference-time stabilization methods. Appendix~\ref{sec:supp-relation} further distinguishes GOCS from the architecture--training co-design of Helios and the flow-map formulation of AnyFlow.

\section{Preliminaries}

\subsection{Flow-Matching Video Generator}

Our generator is initialized from Wan2.1~\cite{teamwan2025wan}, a DiT-based video foundation model operating in the VAE latent space. Wan2.1 is trained with Flow Matching~\cite{lipman2023flow}. Let $x_0\!\sim\!p_{\mathrm{data}}$ be a clean video latent and $\epsilon\!\sim\!\mathcal{N}(0,I)$ Gaussian noise. We use the linear forward perturbation
$\Psi(x_0,\epsilon,t)\!\triangleq\!(1{-}t)x_0+t\epsilon$, $t\!\in\![0,1]$, so $t{=}0$ is clean and $t{=}1$ is noise. The model learns the corresponding velocity field, and generation integrates the learned dynamics from the noise endpoint toward the data endpoint.

\subsection{Self-Forcing: Autoregressive Rollout Training}

Self-Forcing~\cite{huang2025selfforcing} post-trains a distilled causal few-step generator by rolling out the model on its own predictions during training. Consequently, the historical contexts observed in training more closely match those encountered at inference, mitigating autoregressive exposure bias.

\paragraph{Intra-chunk composition.}
Let $G_\theta$ be the few-step generator with noise schedule $0\!\equiv\!t_0<t_1<\cdots<t_T$. We denote by $x^k_j$ the latent of chunk~$k$ at level~$t_j$, with $x^k_T\!\sim\!\mathcal{N}(0,I)$ and clean output $x^k\!\equiv\!x^k_0$. The superscript indexes the chunk and the subscript the denoising level. Conditioned on the history cache $c^k$, a chunk is generated by the composition
\begin{equation}
\label{eq:sf-rollout}
    x^k = F_\theta(x_T^k;c^k)
    \;\triangleq\;
    f_{\theta,t_1}^{c^k}\!\circ\cdots\circ\!f_{\theta,t_T}^{c^k}
    \!\left(x_T^k\right),
\end{equation}
where $f_{\theta,t_j}^{c^k}$ predicts a clean latent with $G_\theta$ and re-perturbs it to $t_{j-1}$ through the forward operator $\Psi(\cdot,\epsilon_j^k,t_{j-1})$. Randomness in $x_T^k$ and $\epsilon_j^k\!\sim\!\mathcal{N}(0,I)$ induces the conditional distribution $p_\theta(x^k\mid x^{<k})$, with the past summarized by $c^k$.

\paragraph{Inter-chunk KV-cache coupling.}
The generated chunks are autoregressively coupled in the forward pass through a rolling KV-cache $c^k$. In baseline Self-Forcing, the detached clean prediction of chunk~$k$ (under stop-gradient $\texttt{sg}$) is processed by a separate no-grad cache-update forward,
\begin{equation}
\label{eq:sf-cross}
\begin{aligned}
    u^k &= \texttt{sg}(x^k),\\
    c^{k+1} &= \mathrm{CacheUpdate}_{\texttt{no\text{-}grad}}
    \!\left(c^k,u^k\right).
\end{aligned}
\end{equation}
Chunk~$k\!+\!1$ thus starts from an independent Gaussian latent while remaining conditioned on the detached history in $c^{k+1}$. Since both operations lie outside the differentiable path, $\partial c^{k+1}/\partial x^k=\partial c^{k+1}/\partial\theta=0$: later-chunk losses do not backpropagate through earlier chunks, although their predictions remain numerically conditioned on the generated history.

\subsection{Distribution-Matching Objective and Exit-Step Truncation}

\paragraph{Distribution-matching objective.}
Self-Forcing optimizes a distribution-matching objective over the full generated sequence $x^{1:K}$. Following DMD~\cite{yin2024dmd2,huang2025selfforcing}, let $L\!\triangleq\!D_{\mathrm{KL}}(p_\theta\|p_{\mathrm{data}})$ and perturb the generated video to $x_t^{1:K}=\Psi(x^{1:K},\epsilon,t)$. Its generator gradient is approximated by
\begin{equation}
\label{eq:dmd}
\begin{aligned}
    \nabla_\theta L
    &\approx \mathbb{E}_{t,\epsilon}\!\left[
    g_t^{\top}\frac{\partial x^{1:K}}{\partial\theta}\right],\\
    g_t
    &\triangleq w(t)\!\left[
    s_{\mathrm{fake}}(x_t^{1:K},t)
    -s_{\mathrm{real}}(x_t^{1:K},t)\right],
\end{aligned}
\end{equation}
where $s_{\mathrm{real}}$ is estimated by a fixed pretrained teacher (real score model), $s_{\mathrm{fake}}$ by a model (fake score model) fitted to the generated distribution, and $w(t)$ is the usual timestep-dependent weight. These symbols denote the score-equivalent quantities used by DMD, obtained from the corresponding flow-model predictions. During the generator update, both estimates are treated as constants with respect to $\theta$; hence $g_t$ is a detached direction on the complete video. We write $L^k$ for the per-chunk contribution isolated by the stop-gradient structure (\S\ref{sec:memeff}).

\paragraph{Exit-step truncation and the scaling bottleneck.}
Self-Forcing truncates each few-step denoising chain at an exit index $s\!\in\!\{1,\dots,T\}$. In the general stochastic variant, a single exit index $s$ is sampled uniformly and shared across all chunks in the rollout. In the last-step-only configuration, $s$ is instead fixed to the final step of the denoising schedule. For each supervised chunk, model evaluations before the selected exit in sampling order are executed under no-grad, and every predicted clean latent is detached before being re-perturbed to the next scheduled noise level. The rollout then stops at the selected exit, where only $G_\theta(x_s^k,t_s,c^k)$ is gradient-enabled. This truncation reduces each chunk's differentiable graph to one model evaluation. It does not, however, remove the multi-chunk memory bottleneck: standard full backward must retain one exit-step graph for every supervised chunk until the video-level DMD loss is formed and backpropagated. Thus, for $|\mathcal{G}|$ supervised chunks, peak generator activation memory scales as $O(|\mathcal{G}|M+C)$, where $M$ is the per-chunk graph footprint and $C$ the cache footprint; when all $K$ chunks are supervised, this becomes $O(KM+C)$.

\section{Method}

\begin{figure*}[t]
\centering
\includegraphics[width=0.96\textwidth]{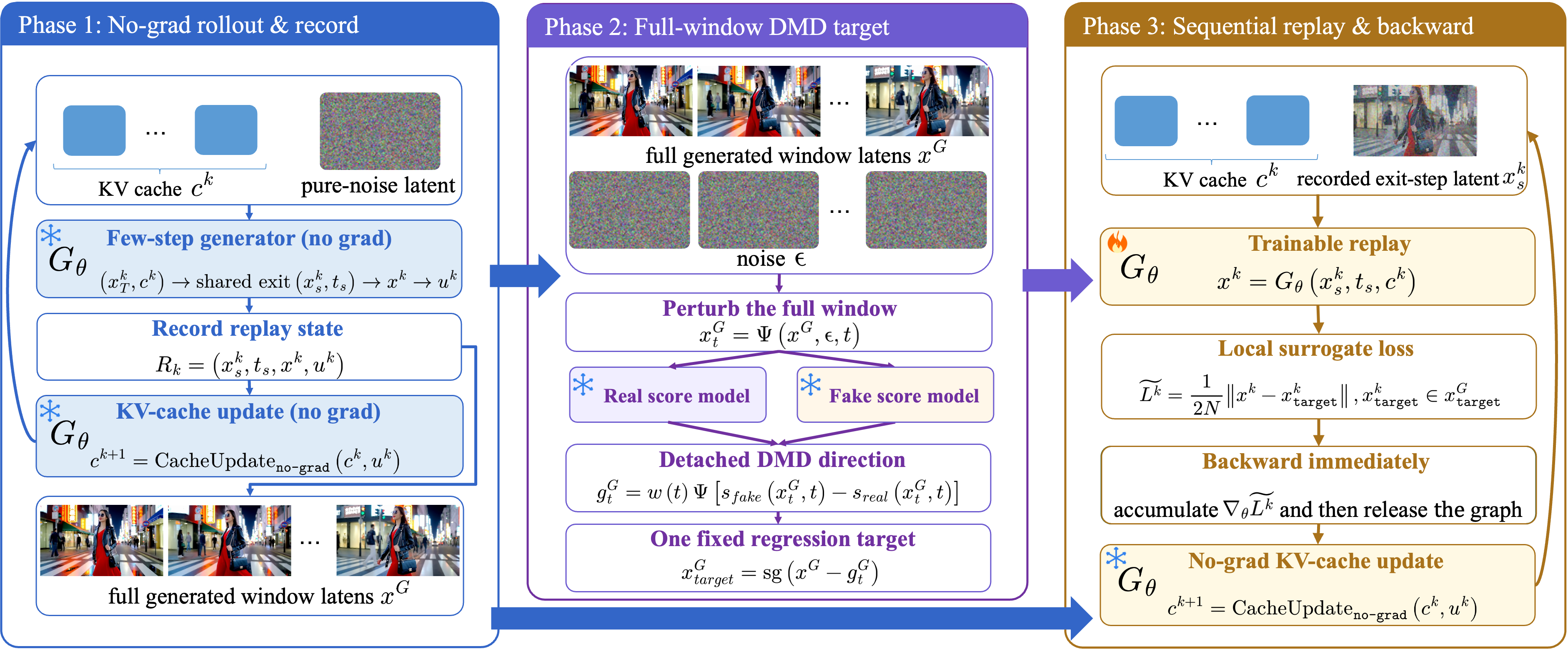}
\caption{Overview of GOCS. Phase~1 records a no-grad rollout and the state needed for exact cache reconstruction; Phase~2 constructs one full-window DMD target; and Phase~3 replays the trajectory while immediately backpropagating each supervised chunk. With stop-gradient transitions and fixed $\theta$, sequential replay matches the full-window gradient while reducing peak generator memory from $O(|\mathcal G|M+C)$ to $O(M+C)$. For simplicity, we omit the optimization step of the fake score model.}
\label{fig:architecture}
\end{figure*}

GOCS reformulates full-window DMD backward as a sequence of
  gradient-equivalent single-chunk backward passes, avoiding the need to retain
  multiple supervised-chunk graphs simultaneously. Figure~\ref{fig:architecture}
  gives an overview of GOCS. Section~\ref{sec:memeff} derives the decomposable
  DMD surrogate, establishes gradient equivalence, and presents the three-phase
  sequential-backward algorithm. Section~\ref{sec:pipeline} then places GOCS
  within the two-stage training pipeline used to obtain a causal few-step
  generator. For clarity, Figure~\ref{fig:architecture} and this section depict
  only the optimization of the generator $G_\theta$; in practice, following
  DMD~\cite{yin2024dmd2,huang2025selfforcing}, the fake score model and
  $G_\theta$ are updated in separate iterations and alternate over the course of
  training, and we omit the learning of the fake score model here for
  simplicity.

\subsection{Memory-Efficient Sequential Chunk Backward}
\label{sec:memeff}

\paragraph{Problem setup.}
Consider a $K$-chunk rollout with a shared exit index $s$ (\S3.3). Let $I_k$ be the frame-index set of chunk~$k$, and let $\mathcal W$ be the chunk-aligned temporal window evaluated by the DMD loss. The supervised suffix is
$\mathcal G\!\triangleq\!\{k:I_k\subseteq\mathcal W\}$; earlier chunks are context-only and are retained solely to construct the history seen by $\mathcal G$. Exit-step truncation leaves one differentiable evaluation per supervised chunk,
$x^k=G_\theta(x_s^k,t_s,c^k)$, while the denoising prefix, re-perturbation transitions, and cache updates are detached. Standard backward therefore retains $|\mathcal G|$ exit-step graphs simultaneously.

\paragraph{A gradient-equivalent DMD surrogate.}
Stack the supervised outputs as $x^{\mathcal G}\!\triangleq\!\operatorname{stack}\{x^k:k\in\mathcal G\}$. From Eq.~\ref{eq:dmd}, the detached DMD direction restricted to this window is
\[
g_t^{\mathcal G}=w(t)\bigl[s_{\mathrm{fake}}(x_t^{\mathcal G},t)-s_{\mathrm{real}}(x_t^{\mathcal G},t)\bigr].
\]
We form a full-window regression target once,
\begin{equation}
\label{eq:xtarget}
    x_{\mathrm{target}}^{\mathcal G}
    \;\triangleq\;
    \operatorname{sg}\!\left(x^{\mathcal G}-g_t^{\mathcal G}\right),
\end{equation}
and optimize the surrogate
\begin{equation}
\label{eq:loss-decomp}
    \widetilde L
    =\sum_{k\in\mathcal G}\widetilde L^k,
    \qquad
    \widetilde L^k
    =\frac{1}{2N}\left\|x^k-x_{\mathrm{target}}^k\right\|_2^2,
\end{equation}
where $N\!\triangleq\!\operatorname{numel}(x^{\mathcal G})$. Since $x_{\mathrm{target}}^{\mathcal G}$ is detached, $\partial\widetilde L/\partial x^{\mathcal G}=g_t^{\mathcal G}/N$; hence $\widetilde L$ has the same generator gradient as the mean-reduced DMD objective, although their scalar values need not coincide.

\begin{theorem}[Gradient equivalence]
\label{thm:gradient-equivalence}
Assume that (i)~gradient flow is restricted to the selected exit step; (ii)~all inter-chunk transitions are stop-gradient; (iii)~the recorded cache trajectory is replayed exactly; and (iv)~$\theta$ is fixed until all chunk gradients have accumulated. Then, in exact arithmetic, simultaneous full-window backward and sequential chunk backward yield identical parameter gradients:
\begin{equation}
    \label{eq:equiv}
    \nabla_\theta\widetilde L_{\mathrm{full}}
    =\nabla_\theta\widetilde L_{\mathrm{seq}}.
\end{equation}
\end{theorem}
\emph{Proof sketch.} Stop-gradient makes every entry state $(x_s^k,t_s,c^k)$ constant on the backward path, so
$\nabla_\theta\widetilde L=\sum_{k\in\mathcal G}(\partial\widetilde L^k/\partial x^k)(\partial G_\theta/\partial\theta)|_{x_s^k,t_s,c^k}$.
Sequential replay reconstructs the same entry state and evaluates the same local summand for each $k$. Gradient accumulation is additive, so the resulting parameter gradient is identical. Appendix~\ref{app:proof} provides the complete proof.

\paragraph{Three-phase realization.}
Algorithm~\ref{alg:memeff} implements the theorem. Phase~1 performs the rollout under no-grad and records each exit-step entry state, clean output, and detached cache-update input. Phase~2 evaluates the two DMD scores once on the stacked supervised window and constructs Eq.~\ref{eq:xtarget}. Phase~3 rebuilds the cache in temporal order. A supervised chunk is re-evaluated with gradient and backpropagated immediately; a context-only chunk replays its exit forward under no-grad solely to reproduce the temporal cache trajectory. Reusing the recorded cache inputs reconstructs the Phase-1 state before each local backward, so $\hat{x}^k$ matches $x^k$ up to numerical precision.

\paragraph{Memory and compute.}
Let $M$ be the exit-step activation footprint of one chunk and $C$ the detached rolling-cache footprint. Full backward retains all $|\mathcal G|$ supervised-chunk graphs simultaneously, requiring $O(|\mathcal G|M+C)$ peak generator memory, or $O(KM+C)$ when all $K$ chunks are supervised. Sequential replay keeps at most one differentiable chunk graph resident, reducing the peak to $O(M+C)$, independent of the number of supervised chunks. These bounds cover only per-chunk generator activation graphs; DMD score evaluation has a fixed footprint common to both methods and is therefore omitted. Replay adds approximately two forward evaluations per chunk---one exit-step evaluation and one cache-update forward---in exchange for up to a $|\mathcal G|$-fold reduction in peak activations. This trade-off becomes increasingly favorable for larger backbones and longer supervised windows and is orthogonal to activation checkpointing and parameter sharding. The reduction relies on stop-gradient inter-chunk transitions: allowing cross-chunk derivatives would reintroduce coupled graph retention and invalidate the equivalence.

\subsection{Overall Training Pipeline}
\label{sec:pipeline}

\paragraph{Stage~1: Causal-Forcing ODE Initialization.}
Following Causal Forcing~\cite{zhu2026causalforcing}, we first train an autoregressive diffusion teacher with teacher forcing, then distill its PF-ODE trajectories into a few-step autoregressive student. This stage provides a causal trajectory-aligned initialization for on-policy refinement, so the student already produces coherent autoregressive rollouts before being optimized on its own generated histories. Separating causal initialization from on-policy refinement avoids starting the distribution-matching stage from an unstable rollout distribution.

\paragraph{Stage~2: GOCS Self-Forcing Fine-tuning.}
We then optimize the student with Self-Forcing DMD on its own autoregressive rollouts, replacing simultaneous multi-chunk backward with the GOCS sequential procedure. After constructing the shared full-window target, GOCS changes only the execution of generator backpropagation, replacing full-trajectory graph retention with memory-efficient sequential replay; it does not replace the video-level signal with independent chunk-wise targets. Replay and cache reconstruction are used only during training and do not modify the forward graph. The resulting model is therefore deployed directly as the original four-step autoregressive generator, without additional parameters, cache operations, or denoising steps.

\begin{algorithm}[H]
\caption{Memory-Efficient Single-Chunk Backward}
\label{alg:memeff}
\footnotesize
\begin{algorithmic}[1]
\REQUIRE $G_\theta,s,\{I_k\},\mathcal W,\mathcal C_\theta$
\STATE $\mathcal G\gets\{k:I_k\subseteq\mathcal W\}$ \COMMENT{supervised suffix}
\STATE \textbf{Phase 1: no-grad rollout and record}
\STATE $c\gets\varnothing$; $\mathcal R\gets[\,]$
\FOR{$k=1,\ldots,K$}
  \STATE $(x_s^k,t_s,x^k)\gets\texttt{RolloutToExit}(G_\theta,s,c)$
  \STATE $u^k\gets\texttt{sg}(x^k)$; append $(x_s^k,t_s,x^k,u^k)$ to $\mathcal R$
  \STATE $c\gets\mathcal C_\theta(c,u^k)$ under \texttt{no\_grad}
\ENDFOR
\STATE $x^{\mathcal G}\gets\mathrm{stack}\{x^k:k\in\mathcal G\}$; $N\gets\operatorname{numel}(x^{\mathcal G})$
\STATE \textbf{Phase 2: detached DMD target}
\STATE sample $t,\epsilon$; $x_t^{\mathcal G}\gets\Psi(x^{\mathcal G},\epsilon,t)$
\STATE $\Delta s_t\gets s_{\mathrm{fake}}(x_t^{\mathcal G},t)-s_{\mathrm{real}}(x_t^{\mathcal G},t)$
\STATE $x_{\mathrm{target}}^{\mathcal G}\gets\operatorname{sg}(x^{\mathcal G}-w(t)\Delta s_t)$
\STATE \textbf{Phase 3: sequential replay and backward}
\STATE zero $\theta.\texttt{grad}$; $c\gets\varnothing$
\FOR{$k=1,\ldots,K$}
  \IF{$k\in\mathcal G$}
    \STATE $\hat{x}^k\gets G_\theta(x_s^k,t_s,\operatorname{sg}(c))$
    \STATE $\widetilde L^k\gets\frac{1}{2N}\|\hat{x}^k-x_{\mathrm{target}}^k\|_2^2$
    \STATE $\widetilde L^k.\texttt{backward()}$; release graph
  \ELSE
    \STATE replay $G_\theta(x_s^k,t_s,c)$ under \texttt{no\_grad}
  \ENDIF
  \STATE $c\gets\mathcal C_\theta(c,u^k)$ under \texttt{no\_grad}
\ENDFOR
\RETURN accumulated gradient $\theta.\texttt{grad}$
\end{algorithmic}
\end{algorithm}

\FloatBarrier
\section{Experiments}

We evaluate GOCS on Wan2.1-T2V~\cite{teamwan2025wan} at both 1.3B and 14B scales, focusing on aggregate VBench performance, motion preservation across model scales, and four-step multi-resolution generation.

\begin{table*}[t]
\centering
\small
\setlength{\tabcolsep}{4pt}
\caption{VBench comparison using 81-frame generations. Dynamic Degree is a constituent dimension of the aggregate Quality Score and is reported separately to highlight motion preservation. LightX2V is a four-step accelerated bidirectional video generation model; the other listed methods are causal streaming generators. Top-2 results within each model-scale block and metric are shown in \textbf{bold}. Resolution and NFEs are reported explicitly because competing systems operate under different inference settings.}
\label{tab:vbench}
\begin{tabular}{lccccccc}
\toprule
Method & Scale & Resolution & NFEs & \multicolumn{1}{c}{Quality Dimension} & \multicolumn{3}{c}{Aggregate VBench Scores} \\
\cmidrule(lr){5-5}\cmidrule(lr){6-8}
& & & & Dynamic Degree $\uparrow$ & Quality $\uparrow$ & Semantic $\uparrow$ & Total $\uparrow$ \\
\midrule
\multicolumn{8}{l}{\textit{1.3B Models}} \\
Self-Forcing~\cite{huang2025selfforcing} & 1.3B & $832{\times}480$ & 4 & 70.8 & 85.26 & \textbf{76.53} & 83.52 \\
Causal Forcing~\cite{zhu2026causalforcing} & 1.3B & $832{\times}480$ & 4 & \textbf{87.7} & \textbf{85.70} & 76.29 & \textbf{83.82} \\
\textbf{GOCS} & 1.3B & $832{\times}480$ & 4 & \textbf{83.1} & \textbf{86.12} & \textbf{76.68} & \textbf{84.23} \\
\midrule
\multicolumn{8}{l}{\textit{14B Models}} \\
LightX2V-Wan2.1-14B~\cite{lightx2v} & 14B & $832{\times}480$ & 4 & \textbf{82.2} & 85.16 & \textbf{77.80} & 83.69 \\
Krea-Realtime~\cite{Millon2025Krea} & 14B & $832{\times}480$ & 4 & 80.5 & 84.80 & 76.95 & 83.45 \\
Helios~\cite{yuan2026helios} & 14B & $640{\times}384$ & 6 & 80.83 & 84.98 & 71.58 & 82.30 \\
AnyFlow~\cite{gu2026anyflow} & 14B & $832{\times}480$ & 4 & 75.27 & \textbf{85.82} & \textbf{76.97} & \textbf{84.05} \\
\textbf{GOCS} & 14B & $640{\times}384$ & 4 & \textbf{87.2} & 85.64 & 74.29 & 83.37 \\
\textbf{GOCS} & 14B & $832{\times}480$ & 4 & 81.11 & \textbf{86.08} & 76.26 & \textbf{84.11} \\
\bottomrule
\end{tabular}
\end{table*}

\subsection{Experimental Protocol}

\paragraph{Models and optimization.}
We instantiate GOCS from Wan2.1-T2V~\cite{teamwan2025wan} at 1.3B and 14B scales. Training uses 64 Zhenwu 810E PPUs, each equipped with 96GB of HBM2e memory, and an effective batch size of 64. Following Self-Forcing~\cite{huang2025selfforcing}, we use AdamW ($\beta_1{=}0$, $\beta_2{=}0.999$, weight decay 0.01), generator/critic learning rates of $2{\times}10^{-6}$/$4{\times}10^{-7}$, EMA decay 0.99, and a 5:1 update ratio. Score networks are initialized from the corresponding Wan2.1 checkpoint.
Complete optimization and model configurations are provided in Appendix~\ref{sec:supp-training}.

\paragraph{Training pipeline.}
Stage~1 trains the autoregressive teacher for 6K steps and distills its PF-ODE trajectories for 10K steps. Stage~2 performs 1K steps of on-policy DMD with GOCS sequential backward, taking approximately 50 hours for the 14B model. Training uses approximately 250K VidProM~\cite{wang2024vidprom} prompts, expanded and filtered by Qwen2.5-7B-Instruct, at $832{\times}480$. Inference uses a uniform four-step schedule; the same 14B checkpoint is evaluated at $832{\times}480$ and $640{\times}384$.

\paragraph{Evaluation and baselines.}
We generate 81 frames per VBench~\cite{huang2023vbench} prompt and report the aggregate Quality, Semantic, and Total scores, together with Dynamic Degree as a separately exposed constituent of Quality, plus NFEs. The 1.3B streaming baselines are Self-Forcing~\cite{huang2025selfforcing} and Causal Forcing~\cite{zhu2026causalforcing}. At 14B, Helios~\cite{yuan2026helios}, AnyFlow~\cite{gu2026anyflow}, and Krea-Realtime~\cite{Millon2025Krea} are streaming comparisons, whereas LightX2V~\cite{lightx2v} is included as a four-step accelerated bidirectional reference rather than a streaming baseline. Table~\ref{tab:vbench} reports native resolutions and NFEs explicitly. Quantitative and qualitative comparisons on long-video generation are provided in Appendix~\ref{sec:supp-longvideo}.

\subsection{Main Results}

\paragraph{Results at 1.3B.}
GOCS leads the 1.3B block in Quality (86.12), Semantic (76.68), and Total (84.23). Its Dynamic Degree (83.1) exceeds Self-Forcing (70.8) and trails only Causal Forcing (87.7). Relative to Self-Forcing, GOCS improves Quality, Semantic, and Total by 0.86, 0.15, and 0.71 points, respectively, while raising Dynamic Degree by 12.3 points. All methods use four NFEs at the same resolution, so the improved quality--motion trade-off incurs no additional inference cost.

\paragraph{Results at 14B.}
At $832{\times}480$, GOCS achieves the highest Quality (86.08) and Total (84.11) scores among the compared 14B systems, surpassing AnyFlow (85.82 Quality and 84.05 Total), LightX2V (83.69 Total), and Krea-Realtime (83.45 Total). Its Dynamic Degree reaches 81.11, improving substantially over AnyFlow (75.27) and approaching LightX2V (82.2), while its Semantic score (76.26) remains lower than those of the three $832{\times}480$ baselines. At $640{\times}384$, GOCS outperforms Helios in Total (83.37 versus 82.30) with four rather than six NFEs. Both resolutions use the same 480p-trained checkpoint, confirming multi-resolution inference.

\begin{figure*}[!t]
\centering
\includegraphics[width=0.98\textwidth]{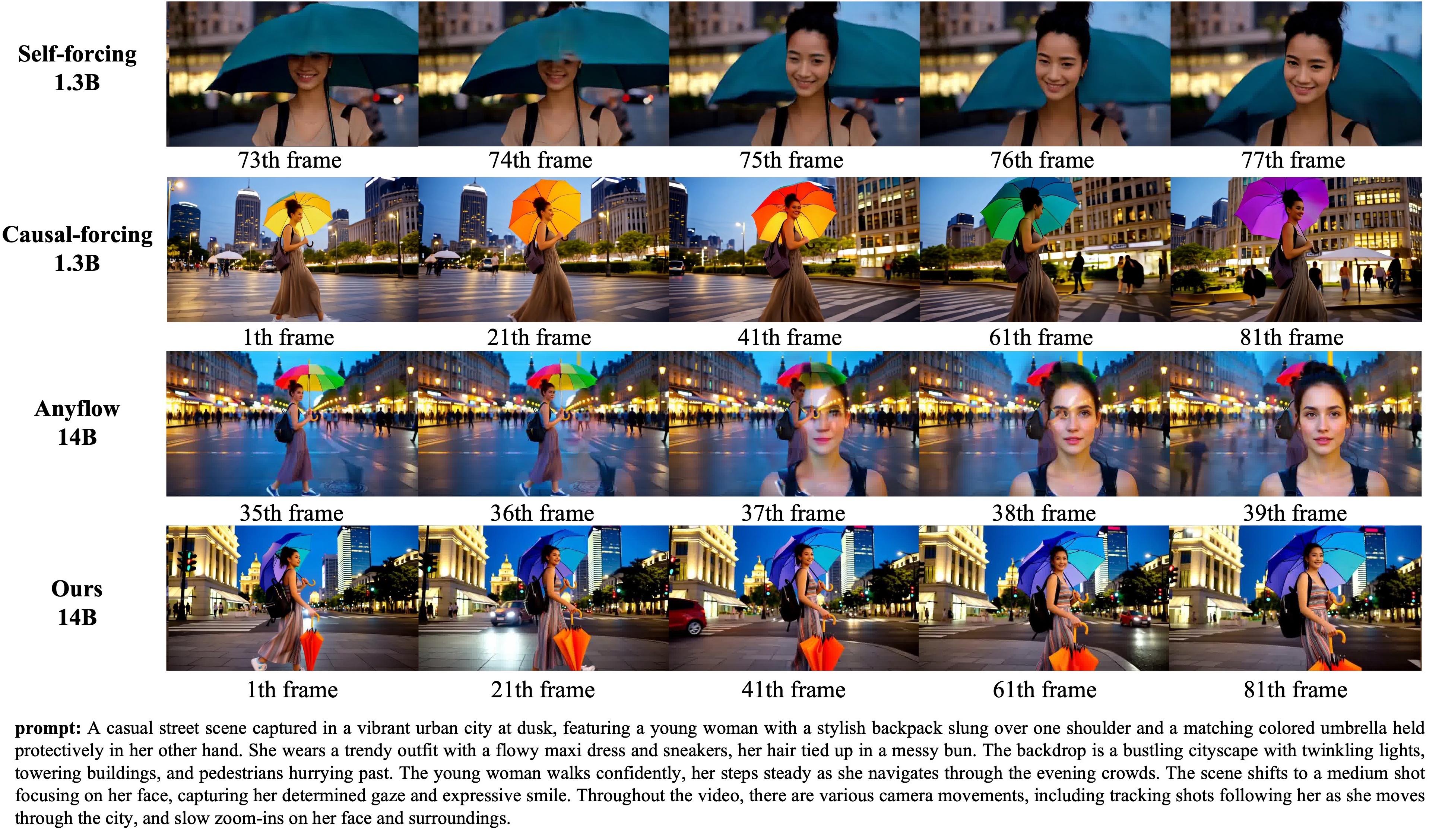}
\caption{Qualitative comparisons on a motion-intensive prompt. Each row shows sampled frames from a generated video, comparing Self-Forcing (1.3B), Causal Forcing (1.3B), AnyFlow (14B), and GOCS (14B). Across both examples, GOCS maintains more consistent scene composition and temporal evolution.}
\label{fig:demo}
\end{figure*}

\paragraph{Qualitative results.}
Figure~\ref{fig:demo} complements the VBench evaluation with a motion-intensive prompt. The streaming baselines exhibit noticeable changes in framing, subject appearance, or scene composition across the generated sequences. In contrast, GOCS maintains more consistent visual identity and scene structure while preserving temporal progression; the 14B model also retains finer-grained details. These comparisons complement Table~\ref{tab:vbench} by showing how the measured motion preservation coexists with visual identity and scene consistency.

\subsection{Practical Memory--Compute Trade-offs}

The 14B results in Table~\ref{tab:vbench} connect the memory reduction derived in \S\ref{sec:memeff} to a practical high-resolution operating point. GOCS supports on-policy refinement at $832{\times}480$ with less than 60GB of memory per GPU while retaining a full-window DMD target. At this resolution, the resulting model attains the highest Quality (86.08) and Total (84.11) scores among the compared 14B models with four NFEs. The same checkpoint can also be evaluated at $640{\times}384$, where it exceeds Helios in Total (83.37 versus 82.30) while using four rather than six NFEs. Thus, the training-memory reduction does not require additional denoising steps or a resolution-specific inference graph.

The savings come with a training-only compute cost. Phase~3 reconstructs the exit evaluation and cache trajectory so that each local loss can be backpropagated and released immediately; deployment still uses the original four-step autoregressive path evaluated in Table~\ref{tab:vbench}. For the 1.3B model under the same 64-GPU setup, GOCS increases the wall-clock time per training iteration by 8.4\% relative to standard Self-Forcing DMD training. This overhead arises primarily from the two additional forward evaluations per chunk---one exit-step evaluation and one cache-update forward---required by sequential replay. Appendix~\ref{sec:supp-cost} provides the profiling protocol and a detailed breakdown of both training time and peak memory.

The equivalence guarantee also clarifies the scope of the method. GOCS does not approximate the full-window DMD direction or replace it with independent chunk-level targets; both score networks still evaluate the stacked supervised window once. After detaching the target, it changes only how generator backpropagation is executed. Exactness therefore relies on the stop-gradient structure of Self-Forcing: methods that intentionally backpropagate through inter-chunk transitions would contain cross-chunk derivative terms and would require a different treatment. Within this setting, sequential replay provides a direct systems trade-off between additional training computation and substantially lower peak activation memory.

\section{Conclusion}

We introduced GOCS, a memory-efficient framework for scaling on-policy streaming video generation. Its central principle is to preserve full-window coupling when constructing the detached distribution-matching target, while decomposing only the backward realization into replayable per-chunk terms. Under stop-gradient transitions, exact cache replay, and fixed parameters during gradient accumulation, sequential chunk backward is gradient-equivalent to simultaneous full-window backward and reduces peak generator memory from $O(|\mathcal{G}|M+C)$ to $O(M+C)$.

Experiments on Wan2.1-T2V demonstrate leading aggregate VBench performance at 1.3B and, at $832{\times}480$, the highest Quality and Total scores among the compared 14B models, including both streaming generators and the accelerated bidirectional LightX2V reference. GOCS retains causal four-step, multi-resolution generation. Together, the theoretical and empirical results show that full-window distribution matching can be realized without retaining all supervised-chunk activation graphs simultaneously, providing a principled route to large-scale streaming post-training.

\paragraph{Limitations and outlook.}
Our analysis characterizes the asymptotic activation-memory reduction, while the 14B experiment establishes practical feasibility with less than 60GB of memory per GPU. But we cannot report the corresponding 14B wall-clock comparison because standard Self-Forcing DMD exceeds the available GPU memory in our setup and therefore cannot be trained at this scale. Broader profiling of throughput and peak memory across rollout lengths and hardware configurations would further characterize the practical trade-offs. Exact gradient equivalence requires stop-gradient inter-chunk transitions, exact cache replay, and fixed parameters during accumulation; cross-chunk backpropagation falls outside this setting. Moreover, our evaluation is limited to Wan2.1, leaving other backbones and interactive controllability for future study. Extending GOCS with more efficient replay, long-term memory, and low-latency control signals could further support interactive content creation, embodied-agent simulation, and continuously evolving world models.

\bibliographystyle{plainnat}
\bibliography{references}

\clearpage
\appendix
\section*{Appendix}

The appendices provide the theoretical, implementation, and empirical details that complement the main paper. Appendix~\ref{app:proof} gives the complete proof of gradient equivalence. Appendix~\ref{sec:supp-training} specifies the training configuration and optimization recipe. Appendix~\ref{sec:supp-longvideo} evaluates long-horizon generation quantitatively and qualitatively. Appendix~\ref{sec:supp-cost} reports the profiling protocol and analyzes the training-time overhead and peak-memory reduction. Finally, Appendix~\ref{sec:supp-relation} clarifies how GOCS differs from Helios and AnyFlow. Together, these sections substantiate the method's exactness, reproducibility, long-video behavior, and systems trade-offs.

\section{Proof of the Gradient Equivalence Theorem}
\label{app:proof}

We prove Theorem~\ref{thm:gradient-equivalence}, which states that simultaneous full-window backward and sequential chunk backward produce the same generator gradient under the stated replay and stop-gradient assumptions.

\paragraph{Notation.}
Let $\mathcal G$ be the supervised chunk set defined in \S\ref{sec:memeff}. For each $k\in\mathcal G$, denote the recorded exit-step entry state by $q^k=(x_s^k,t_s,c^k)$ and the corresponding output by $x^k=G_\theta(q^k)$. Equation~\ref{eq:loss-decomp} gives $\widetilde L=\sum_{k\in\mathcal G}\widetilde L^k$, where $\widetilde L^k=\tfrac{1}{2N}\|x^k-x_{\mathrm{target}}^k\|_2^2$. The target and every component of $q^k$ are detached.

\paragraph{Full Backward Gradient.}
Applying the chain rule to the total loss:
\begin{equation}
    \nabla_\theta\widetilde L
    =\sum_{k\in\mathcal G}
    \frac{\partial\widetilde L^k}{\partial x^k}
    \frac{d x^k}{d\theta}.
\end{equation}
For each chunk, the total derivative expands as:
\begin{equation}
    \frac{d x^k}{d\theta}
    =\left.\frac{\partial G_\theta}{\partial\theta}\right|_{q^k}
    +\underbrace{\frac{\partial G_\theta}{\partial q^k}
    \frac{d q^k}{d\theta}}_{=0\;\text{(stop-gradient)}}.
\end{equation}
The exit-step input and cache are constants on the backward path, including for the first supervised chunk; hence $d q^k/d\theta=0$. Each chunk therefore contributes only the local parameter derivative
\begin{equation}
    \frac{d x^k}{d\theta}
    =\left.\frac{\partial G_\theta}{\partial\theta}\right|_{q^k}.
\end{equation}
Substituting back, the full backward gradient is:
\begin{equation}
    \nabla_\theta\widetilde L_{\mathrm{full}}
    =\sum_{k\in\mathcal G}
    \frac{\partial\widetilde L^k}{\partial x^k}
    \left.\frac{\partial G_\theta}{\partial\theta}\right|_{q^k}.
\end{equation}

\paragraph{Memory-Efficient Backward Gradient.}
The sequential procedure reconstructs the cache in temporal order, including context-only chunks. Reapplying each recorded detached cache input ensures that the replayed state $\widehat q^k$ and output $\widehat x^k$ satisfy $\widehat q^k=q^k$ and $\widehat x^k=x^k$ in exact arithmetic. It follows that
\begin{equation}
    \nabla_\theta\widetilde L_{\mathrm{seq}}
    =\sum_{k\in\mathcal G}
    \frac{\partial\widetilde L^k}{\partial \widehat x^k}
    \left.\frac{\partial G_\theta}{\partial\theta}\right|_{\widehat q^k}
    =\nabla_\theta\widetilde L_{\mathrm{full}}.
\end{equation}
The equality holds term by term. Because $\theta$ remains fixed until every term has been accumulated, their sum is preserved. $\hfill\blacksquare$

\paragraph{Why the assumptions matter.}
If an inter-chunk transition were differentiable, $d q^k/d\theta$ would introduce indirect cross-chunk terms that a local replay backward does not capture. If the replayed cache differed from the rollout cache, the local Jacobians would be evaluated at different states. Finally, updating $\theta$ between chunks would evaluate later terms at different parameters. Any of these changes turns the equality into, at best, an approximation.

\section{Training Details}
\label{sec:supp-training}

This section collects in one place the full training configuration of GOCS, consolidating the optimization recipe and the 14B configuration summarized in the main paper. The two-stage pipeline (Stage~1: autoregressive teacher and PF-ODE distillation; Stage~2: on-policy DMD with GOCS sequential backward) and the training data follow the main paper and are not repeated here; we focus on the optimization and configuration details.

\paragraph{Hardware and optimization.}
Training uses 64 Zhenwu 810E PPUs, each equipped with 96\,GB of HBM2e memory, and an effective batch size of 64. Following Self-Forcing~\cite{huang2025selfforcing}, we use AdamW ($\beta_1{=}0$, $\beta_2{=}0.999$, weight decay 0.01) for both the generator $G_\theta$ and the fake-score model $s_{\mathrm{fake}}$, with learning rates of $2{\times}10^{-6}$ and $4{\times}10^{-7}$ respectively, an EMA decay of 0.99, and a 5:1 update ratio between $s_{\mathrm{fake}}$ and $G_\theta$ (i.e., $s_{\mathrm{fake}}$ is updated five times per $G_\theta$ update). Both the fake-score and real-score models are initialized from the corresponding Wan2.1-T2V-14B~\cite{teamwan2025wan} checkpoint. The real-score model $s_{\mathrm{real}}$ is kept frozen throughout training; only $G_\theta$ and $s_{\mathrm{fake}}$ are optimized.

\begin{table}[t]
\centering
\footnotesize
\setlength{\tabcolsep}{6pt}
\caption{Training configuration for GOCS (14B).}
\label{tab:gocs-14b-config}
\begin{tabular}{lc}
\toprule
Configuration & GOCS (14B) \\
\midrule
Global batch size                   & 64 \\
Chunk size                           & 3 \\
$s_{\mathrm{real}}$ initialization      & Wan2.1-T2V-14B \\
$s_{\mathrm{fake}}$ initialization      & Wan2.1-T2V-14B \\
Real-score CFG weight                & 5.0 \\
Optimizer\textsuperscript{*}         & AdamW \\
$\quad\beta_1, \beta_2$              & $0$, $0.999$ \\
$\quad$Weight decay                  & 0.01 \\
Learning rate ($G_\theta$)           & $2\times10^{-6}$ \\
Learning rate ($s_{\mathrm{fake}}$)    & $4\times10^{-7}$ \\
Learning rate schedule                          & Constant \\
Gradient clipping                    & 10 \\
EMA start step                           & 100 \\
EMA decay                            & 0.99 \\
Training steps                       & 1000 \\
Numerical precision                  & BF16 \\
Accelerators used                    & 64 \\
\bottomrule
\end{tabular}
\vspace{2pt}

\footnotesize\textsuperscript{*}Optimizer, gradient clipping, and learning rate schedule settings apply jointly to $G_\theta$ and $s_{\mathrm{fake}}$.
\end{table}

Table~\ref{tab:gocs-14b-config} summarizes the 14B training configuration in full, including the chunk size, real/fake-score model initialization, classifier-free guidance(CFG) weight, learning rate schedule, gradient clipping, EMA, and precision settings referenced in the main text.

\paragraph{Open-source plan.}
To facilitate reproducibility and follow-up research, we plan to release the GOCS training code, the training recipe described above, and the trained 1.3B and 14B checkpoints. GOCS reduces the memory footprint of on-policy streaming refinement to an envelope that fits on mainstream training accelerators. We hope that releasing both the method and the models will lower the barrier to entry and advance scalable on-policy training, long-horizon streaming video generation, and memory-efficient adaptation of large video foundation models.

\section{Long-Video Generation}
\label{sec:supp-longvideo}
\subsection{Quantitative Comparison}
\label{sec:supp-longvideo-quant}

\paragraph{Training-regime distinction.}
Before presenting the quantitative comparison, we distinguish methods by whether their model parameters are explicitly optimized for long-horizon generation. \emph{Without long-video-specific training}: GOCS and Causal Forcing~\cite{zhu2026causalforcing} are trained only on short rollouts and are extended to 321 frames using training-free Infinity-RoPE~\cite{Yesiltepe2025infinityrope}; Krea-Realtime~\cite{Millon2025Krea} is trained with finite-window Self-Forcing and obtains long-form stability primarily from inference-time KV-cache recomputation and attention bias. \emph{With long-video-specific training}: Rolling Forcing~\cite{liu2025rollingforcing} performs distillation over extended rolling windows conditioned on self-generated histories, while Helios~\cite{yuan2026helios} explicitly simulates long-video drifting during training. We mark these long-video-trained methods with \textsuperscript{$\dagger$} in Table~\ref{tab:supp-longvideo}. Consequently, comparisons across the two regimes measure practical long-horizon performance but are not training-matched comparisons.

The main paper reports aggregate VBench~\cite{huang2023vbench} scores on 81-frame generations (Table~1 of the main paper). Here we extend the evaluation to longer horizons to assess temporal coherence and error accumulation beyond the short-clip regime. We generate 321 frames per prompt and report the same aggregate VBench-Long~\cite{huang2025vbench++} dimensions used in the main paper---Quality, Semantic, and Total---together with Dynamic Degree, Subject Consistency, and Background Consistency. Each method is evaluated at its reported native resolution and step count. Table~\ref{tab:supp-longvideo} compares GOCS against the streaming long-video generators Helios~\cite{yuan2026helios} and Krea-Realtime~\cite{Millon2025Krea}.

\begin{table*}[t]
\centering
\footnotesize
\setlength{\tabcolsep}{4pt}
\caption{VBench-Long comparison using 321-frame generations. Dynamic Degree (Dyn.\ Deg.), Subject Consistency (Subj.\ Cons.), and Background Consistency (Bg.\ Cons.) are constituent dimensions of the aggregate Quality Score and are reported separately to highlight motion preservation and temporal coherence. All listed methods are causal streaming generators. Top-2 results within each scale block and metric are shown in \textbf{bold}, including ties. Resolution and NFEs are reported explicitly because competing systems operate under different inference settings. \textsuperscript{$\dagger$}~Methods use long-video-specific training; unmarked methods do not. Results across these regimes are not training-matched comparisons.}
\label{tab:supp-longvideo}
\begin{tabular}{lcccccccc}
\toprule
Method & Resolution & NFEs & \multicolumn{3}{c}{Quality Dimension} & \multicolumn{3}{c}{Aggregate VBench Scores} \\
\cmidrule(lr){4-6}\cmidrule(lr){7-9}
& & & Dyn.\ Deg.\ $\uparrow$ & Subj.\ Cons.\ $\uparrow$ & Bg.\ Cons.\ $\uparrow$ & Quality $\uparrow$ & Semantic $\uparrow$ & Total $\uparrow$ \\
\midrule
\multicolumn{9}{l}{\textit{1.3B Models}} \\
Causal Forcing~\cite{zhu2026causalforcing} & $832{\times}480$ & 4 & \textbf{97.2} & 87.42 & 90.68 & 83.22 & 73.04 & 81.18 \\
Rolling Forcing\textsuperscript{$\dagger$}~\cite{liu2025rollingforcing} & $832{\times}480$ & 4 & 47.22 & \textbf{95.18} & \textbf{95.84} & \textbf{83.86} & \textbf{76.50} & \textbf{82.38} \\
\textbf{GOCS} & $832{\times}480$ & 4 & \textbf{90.27} & \textbf{88.71} & \textbf{92.34} & \textbf{84.03} & \textbf{74.13} & \textbf{82.05} \\
\midrule
\multicolumn{9}{l}{\textit{14B Models}} \\
Krea-Realtime\textsuperscript{$\dagger$}~\cite{Millon2025Krea} & $832{\times}480$ & 4 & \textbf{93.05} & 84.63 & 87.72 & 82.19 & 71.10 & 79.97 \\
Helios\textsuperscript{$\dagger$}~\cite{yuan2026helios} & $640{\times}384$ & 6 & \textbf{87.5} & 90.16 & \textbf{95.09} & \textbf{84.19} & 71.28 & 81.61 \\
\textbf{GOCS} & $640{\times}384$ & 4 & 70.83 & \textbf{93.50} & \textbf{93.65} & \textbf{84.19} & \textbf{73.19} & \textbf{81.99} \\
\textbf{GOCS} & $832{\times}480$ & 4 & 73.61 & \textbf{92.98} & 92.67 & \textbf{84.35} & \textbf{75.35} & \textbf{82.55} \\
\bottomrule
\end{tabular}
\end{table*}

\paragraph{Discussion.}
The 321-frame results show a mixed rather than uniformly dominant comparison. At the 1.3B scale and under the same resolution and NFE count, GOCS improves Quality (84.03 vs.\ 83.86) and Dynamic Degree (90.27 vs.\ 47.22) over Rolling Forcing, but trails it in Semantic (74.13 vs.\ 76.50), Total (82.05 vs.\ 82.38), Subject Consistency (88.71 vs.\ 95.18), and Background Consistency (92.34 vs.\ 95.84). These numbers are not a training-matched comparison: Rolling Forcing is explicitly post-trained for long-horizon generation, whereas GOCS receives no long-video training. Accordingly, we interpret Rolling Forcing as a specialized reference and do not claim that GOCS surpasses it across all reported metrics. At the 14B scale, GOCS at $832{\times}480$ records Quality 84.35, Semantic 75.35, and Total 82.55; its $640{\times}384$ variant records 84.19, 73.19, and 81.99, respectively. The two GOCS variants provide strong Subject Consistency within the 14B block (93.50 and 92.98), while their Dynamic Degree (70.83 and 73.61) trails Krea-Realtime (93.05) and the long-video-trained Helios (87.5). At the same $640{\times}384$ resolution, GOCS matches Helios in Quality (84.19) and has a higher Total score (81.99 vs.\ 81.61) while using four rather than six NFEs; this comparison is matched in resolution but not in training regime. Overall, the results support competitive long-horizon generalization without specialized long-video training, rather than across-the-board superiority.

\paragraph{Quality and temporal coherence.}
Beyond the aggregate figures, GOCS exhibits a different balance between motion and consistency. The long-video-specialized Rolling Forcing reports higher Subject and Background Consistency than the 1.3B GOCS model (95.18 / 95.84 vs.\ 88.71 / 92.34), whereas GOCS has a substantially higher Dynamic Degree (90.27 vs.\ 47.22) without long-video-specific training. At 14B, GOCS remains competitive in Subject and Background Consistency while preserving nontrivial motion, although the absence of a 14B Rolling Forcing result precludes a matched-scale comparison. The qualitative examples in \S\ref{sec:supp-longvideo-qual} provide complementary evidence about subject identity and scene structure, but should be interpreted together with the full metric profile rather than as evidence of uniform superiority.

\begin{figure*}[!t]
\centering
\includegraphics[width=0.98\textwidth]{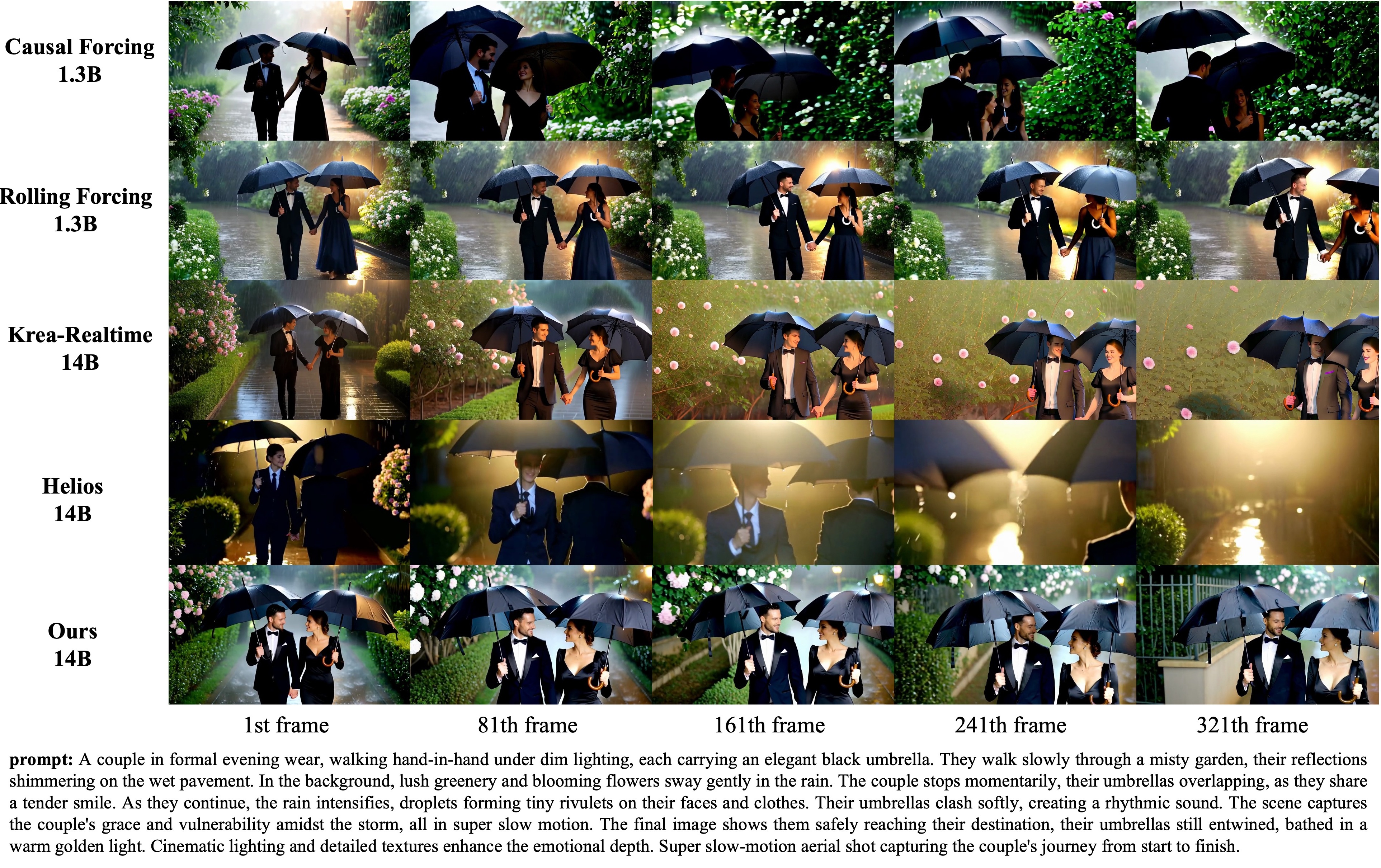}
\caption{Qualitative comparison on long-video generation. Each row shows uniformly sampled frames from a 321-frame generation, comparing Causal Forcing (1.3B), Rolling Forcing (1.3B), Krea-Realtime (14B), Helios (14B) and GOCS (14B). Across both examples, GOCS maintains more consistent scene composition and temporal evolution.}
\label{fig:supp-longvideo-qual}
\end{figure*}

\subsection{Qualitative Comparison}
\label{sec:supp-longvideo-qual}

To complement the quantitative results in \S\ref{sec:supp-longvideo-quant}, we provide qualitative comparisons on long-horizon, motion-intensive prompts. Each row of Figure~\ref{fig:supp-longvideo-qual} samples frames uniformly across a 321-frame generation, comparing streaming baselines---Causal Forcing and Rolling Forcing at 1.3B, and Krea-Realtime and Helios at 14B---against GOCS at 14B. The comparison focuses on visual identity consistency, scene-structure stability, and temporal progression over the extended horizon. As illustrated in Figure~\ref{fig:supp-longvideo-qual}, Causal Forcing shows noticeable changes in the woman's clothing across the sequence, generating an extraneous additional person by frame 241. Rolling Forcing exhibits similarly inconsistent clothing appearance and, in addition, produces noticeably slow and under-dynamic motion, failing to capture the motion intensity specified by the prompt. Krea-Realtime and Helios, in contrast, suffer from more severe visual collapse due to error accumulation, exemplified by a clear facial identity shift in Krea-Realtime at frame 81. In contrast, GOCS at 14B maintains consistent visual identity and stable scene structure throughout the 321-frame sequence, exhibiting no noticeable drift or collapse compared to the baselines.

\paragraph{Observations.}
In the shown motion-intensive, long-horizon examples, several streaming baselines exhibit subject-identity drift or discontinuities in background and scene structure as generation progresses. GOCS preserves subject identity and scene composition more consistently in these examples and progresses without obvious abrupt jumps. These observations complement Table~\ref{tab:supp-longvideo}: GOCS offers a competitive balance between motion and temporal consistency, while Rolling Forcing remains stronger on several consistency and aggregate metrics. The qualitative comparison therefore illustrates representative behavior rather than establishing superiority on every dimension.

\section{Analysis of Additional Training Time and Peak Memory Reduction}
\label{sec:supp-cost}

As noted in the main text, the peak generator memory reduction from $O(|\mathcal{G}|M+C)$ to $O(M+C)$ achieved by GOCS comes at the cost of additional training computation relative to standard Self-Forcing DMD. This section quantifies both sides of that trade-off: we first describe the profiling protocol used to obtain these measurements (\S\ref{sec:supp-cost-protocol}), and then report the additional per-iteration wall-clock time (\S\ref{sec:supp-cost-time}) and the reduction in peak memory (\S\ref{sec:supp-cost-mem}), each measured on the 1.3B model under the 64-accelerator setup of \S\ref{sec:supp-training}.

\subsection{Profiling protocol}
\label{sec:supp-cost-protocol}
We profile one training iteration of the 1.3B model under the 64-accelerator setup, averaged over 100 iterations, and report separately the per-phase wall-clock time and peak device memory for standard Self-Forcing DMD and GOCS. Since GOCS modifies only the training procedure of the generator $G_\theta$, we report compute and memory cost solely for training $G_\theta$, omitting the fake-score model $s_{\mathrm{fake}}$, which is updated in separate alternating iterations. To eliminate stochasticity introduced by exit-step truncation, both GOCS's Phase~1 and standard Self-Forcing DMD's rollout adopt a fixed four-step denoising schedule. GOCS's three phases---no-grad rollout and recording (Phase~1), detached DMD-target construction (Phase~2), and sequential replay with per-chunk backward (Phase~3)---correspond respectively to standard Self-Forcing DMD's rollout, loss computation, and single joint full-window backward pass. To further isolate the source of the overhead, we decompose Phase~3 into two sub-steps: \emph{replay}, which reconstructs the local computation graph for each chunk via the two additional forward evaluations described above, and \emph{backward}, which performs the local backward pass and corresponds directly to the backward computation in standard Self-Forcing DMD. Table~\ref{tab:supp-timing} presents the wall-clock breakdown, and Table~\ref{tab:supp-memory} the peak-memory comparison.

\subsection{Additional Training-Compute Overhead}
\label{sec:supp-cost-time}

\paragraph{Overhead analysis.}
GOCS introduces a modest 8.4\% increase in total iteration time (80.675s vs.\ 74.405s for standard Self-Forcing DMD). As expected, Phase~1 (rollout) and Phase~2 (DMD-loss/target construction) closely match their standard Self-Forcing DMD counterparts: 14.400s vs.\ 14.485s for the rollout, and 50.171s vs.\ 50.160s for the DMD-loss computation, confirming that these two steps are unaffected by GOCS. The optimizer step is likewise negligible for both methods. Within Phase~3, the backward step itself is also nearly unchanged (9.835s vs.\ 9.759s), confirming that GOCS does not alter the cost of the backward pass. The overhead is therefore almost entirely attributable to the replay step, which takes 6.268s and has no counterpart in standard Self-Forcing DMD, accounting for 99.97\% of the 6.270s overall increase in total iteration time.

This isolates the source of the overhead to the two additional forward evaluations per chunk required by sequential replay, as noted in the main text: one exit-step evaluation to reconstruct the local computation graph for the subsequent backward pass, and one no-grad cache-update forward to refresh the KV-cache for the next chunk. Standard Self-Forcing DMD requires neither, since the full computation graph across the entire window is retained in memory. As a sanity check, Phase~1 performs five forward passes per chunk (four denoising steps plus one cache-update forward), so the replay overhead should be roughly $40\%$ of the Phase~1 cost; the measured 6.268s is indeed close to this expectation (43.5\% of 14.400s), corroborating that replay's cost is driven by these two extra forward evaluations.

\begin{table}[t]
\centering
\footnotesize
\setlength{\tabcolsep}{4pt}
\caption{Per-phase wall-clock time (seconds) for one training iteration of the 1.3B model, averaged over 100 iterations, on the 64-accelerator setup. The aligned blocks make explicit that Self-Forcing DMD's rollout, DMD-loss computation, and backward correspond to GOCS Phases~1, 2, and 3, respectively; GOCS Phase~3 additionally contains replay.}
\label{tab:supp-timing}
\setlength{\tabcolsep}{3pt}
\begin{tabular}{clrlr}
\toprule
\multirow{2}{*}{Block} & \multicolumn{2}{c}{Self-Forcing DMD} & \multicolumn{2}{c}{GOCS} \\
\cmidrule(lr){2-3}\cmidrule(lr){4-5}
& Operation & Time & Operation & Time \\
\midrule
1 & Rollout & 14.485 & Phase~1: Rollout & 14.400 \\
2 & DMD loss & 50.160 & Phase~2: DMD target & 50.171 \\
\midrule
\multirow{3}{*}{3} & \multirow{2}{*}{Backward} & \multirow{2}{*}{9.759} & Phase~3a: Replay & 6.268 \\
& & & Phase~3b: Backward & 9.835 \\
& \textit{Block total} & \textit{9.759} & \textit{Phase~3 total} & \textit{16.103} \\
\midrule
-- & Optimizer update & 0.001 & Optimizer update & 0.001 \\
\midrule
\multicolumn{2}{l}{Total} & 74.405 & \multicolumn{1}{l}{Total} & 80.675 \\
\bottomrule
\end{tabular}
\end{table}

\subsection{Peak Memory Reduction}
\label{sec:supp-cost-mem}

The wall-clock overhead analyzed above is the cost GOCS pays for its memory benefit. As derived in the main text, full backward retains all $|\mathcal{G}|$ supervised-chunk graphs simultaneously, requiring $O(|\mathcal{G}|M+C)$ peak generator activation memory, whereas sequential replay keeps at most one differentiable chunk graph resident, reducing the peak to $O(M+C)$, independent of the number of supervised chunks. Here we corroborate this asymptotic reduction empirically.

\begin{table}[t]
\centering
\footnotesize
\setlength{\tabcolsep}{6pt}
\caption{Peak device memory during training on the 64-accelerator setup. At 1.3B, all settings are matched to isolate the effect of sequential replay. At 14B, GOCS fits within the 96\,GB device budget, whereas standard Self-Forcing DMD is not trainable.}
\label{tab:supp-memory}
\setlength{\tabcolsep}{4pt}
\begin{tabular}{lcc}
\toprule
Metric & Self-Forcing DMD & GOCS \\
\midrule
\multicolumn{3}{l}{\textit{1.3B at $832{\times}480$ (matched settings)}} \\
\quad Peak memory & 48.65\,GB & \textbf{27.78\,GB} \\
\quad Memory saving & -- & \textbf{$\downarrow\,$20.87\,GB (42.9\%)} \\
\midrule
\multicolumn{3}{l}{\textit{14B at $832{\times}480$ (96\,GB device budget)}} \\
\quad Peak memory & $>$96\,GB (OOM) & \textbf{$<$60\,GB} \\
\quad Training status & Not trainable & \textbf{Trainable} \\
\bottomrule
\end{tabular}
\end{table}

\paragraph{Memory analysis.}
At the 1.3B scale, where standard Self-Forcing DMD is trainable, GOCS reduces peak memory per device from 48.65\,GB to 27.78\,GB, saving 20.87\,GB (42.9\%). Equivalently, standard Self-Forcing DMD uses approximately $1.75\times$ as much peak memory as GOCS. This empirical reduction is consistent with the $O(|\mathcal{G}|M+C)\to O(M+C)$ analysis: standard full backward retains all supervised-chunk computation graphs simultaneously, whereas GOCS releases each graph before constructing the next, so its peak contains only one per-chunk activation footprint $M$. The end-to-end reduction is smaller than the idealized $|\mathcal{G}|$-fold reduction in the activation component because both methods retain the cache footprint $C$, together with the fixed DMD score-evaluation footprint omitted from the asymptotic bound.

At 14B, the memory benefit is not merely a relative improvement but an enabler: standard Self-Forcing DMD exceeds the 96\,GB HBM2e budget of a single device and cannot be trained at $832{\times}480$. Because the run terminates with an out-of-memory error, its exact peak requirement and wall-clock time cannot be measured on this hardware. GOCS, by contrast, trains the 14B model on-policy at $832{\times}480$ within the $<$60\,GB-per-device envelope reported in the main paper. The 1.3B measurement therefore provides the controlled, same-settings evidence for the peak-memory reduction, while the 14B result demonstrates that this reduction makes 480p on-policy refinement practical at scale.

Taken together, \S\ref{sec:supp-cost-time} and \S\ref{sec:supp-cost-mem} characterize the systems trade-off at the heart of GOCS: a modest 8.4\% per-iteration wall-clock cost---almost entirely from the two extra forward evaluations of sequential replay---buys a 42.9\% peak-memory reduction at 1.3B and, more importantly, turns 14B 480p on-policy training from a memory-prohibitive procedure into a feasible one, without modifying the inference stack.

\section{Relation to Helios and AnyFlow}
\label{sec:supp-relation}

Helios~\cite{yuan2026helios}, AnyFlow~\cite{gu2026anyflow}, and GOCS improve scalability at different levels. Helios uses architecture--training co-design, compressing historical and noisy context, reducing spatial resolution to a fixed $640{\times}384$, and explicitly simulating long-video drifting; this fixed-resolution training, however, sacrifices the arbitrary-resolution generation capability of the original Wan2.1-T2V-14B base model. AnyFlow instead reformulates endpoint prediction as arbitrary-interval flow-map learning and replaces groups of diffusion-time Euler steps with learned shortcuts for efficient trajectory construction and any-step sampling. Its ``backward simulation'' traverses the diffusion trajectory and is distinct from gradient backpropagation.

GOCS changes none of the generator, the diffusion trajectory, the full-window DMD target, or the inference procedure. It separates globally constructed supervision from graph residency: the DMD direction is computed once over the stacked window, while only one autoregressive video-chunk graph is replayed and backpropagated at a time. Under the assumptions in the main paper, this procedure is gradient-equivalent to simultaneous full-window backward rather than an approximation. GOCS is therefore objective-preserving, reduces peak generator activation memory from $O(|\mathcal{G}|M+C)$ to $O(M+C)$ independent of the number of supervised chunks, and is orthogonal to context compression, shortcut flow maps, sharding, and long-video-specific training.

\paragraph{Hardware scope.}
Neither Helios nor AnyFlow reports a hardware-matched peak-memory result for \emph{standard} 14B Self-Forcing DMD. Helios states that up to four 14B model instances fit within 80\,GB but omits its actual training hardware. AnyFlow reports eight-H100 cost profiling only for Wan2.1-T2V-1.3B; its 14B card count and per-device peak memory are undisclosed. Both also change the architecture or distillation formulation; hence, their 14B feasibility does not contradict the $>96$\,GB OOM result for standard Self-Forcing DMD under our matched $832{\times}480$ setting in Table~\ref{tab:supp-memory}.

\end{document}